\documentclass[conference]{IEEEtran}
\usepackage{amsmath,amssymb}
\usepackage{graphicx}
\usepackage{booktabs}
\usepackage{textcomp}
\usepackage[colorlinks=true,linkcolor=black,citecolor=black,urlcolor=black]{hyperref}

\begin{document}

\title{Beyond Concatenation: Cross-Modal Attention with Gated Fusion and Transformer Encoders for Urdu Multimodal Hate Speech Detection}

\author{\IEEEauthorblockN{Saqib Hussain Bangash$^{1}$, Tila Muhammad$^{2}$, Muhammad Haris Imran$^{3}$, Dr. Javaria Fatima$^{4}$, and Muhammad Atif Saeed$^{5}$}
\IEEEauthorblockA{FAST NUCES, Islamabad, Pakistan}}

\maketitle

\begin{abstract}
Hate speech in low resource languages often hides inside memes, where a short text and an image only turn abusive together. Saddozai et al.\ built a detector for Urdu tweets on MMHS11K: one BiLSTM for the tweet, one for the text inside the image, and an EfficientNetB1 for the image, joined by simple concatenation. They reported 81.5\% accuracy for Urdu and 75.3\% for English. We take that system apart along three lines. First, we swap concatenation for cross-modal attention with gated fusion. It weighs the three sources for each sample and turns the image text source off entirely when it is missing, and it is missing in 72.7\% of the data. Second, we follow the authors' own future work and replace the encoders with pre-trained Transformers, XLM-RoBERTa for both text sources and a Vision Transformer for the image. Third, we compare three fusion placements, early, intermediate, and late, on the same encoders, data split, and seed. On the original encoders the two fusion rules are tied within noise, with three seed means of 80.20\% for our fusion and 80.32\% for concatenation. On Transformer encoders the picture changes. Early fusion reaches 87.73\% $\pm$ 0.44 averaged over three training seeds. Intermediate fusion drops to 81.86\% $\pm$ 3.84 (85.73\% $\pm$ 1.26 for concatenation). Late fusion, a learned mix of joint and single modality branch scores, reaches 87.95\% averaged over three training seeds (88.14\% for the first seed), 6.45 points above the baseline paper on average. The same late fusion system trained on the English translation columns reaches 87.30\% $\pm$ 0.39 averaged over three training seeds, 12.00 points above the baseline paper's English result. A per class error analysis (seed 42) shows intermediate fusion hurts Hate recall in particular, while the best system makes balanced errors. The gains come from the encoders and from fusion at the decision level, not from the early fusion rule on its own. We report every comparison in full, including significance tests and the negative result for intermediate fusion.
\end{abstract}


\section{Introduction}
Most hate speech research still works on English text. But a lot of harmful content on South Asian social media is written in Urdu and packaged as memes. In a meme, the text alone can look harmless. The image alone can look harmless. Put them together and the message is abusive. A detector that reads only one of the two will miss those cases. That is why multimodal models matter here.

The problem is also a mathematical one. A multimodal classifier is a function of several vector valued inputs. How those vectors are combined, by a fixed concatenation, by data dependent attention weights, or by a learned mix of scores, decides what interactions the function can express. It also decides how the function behaves when one input is absent.

Saddozai et al.\ \cite{saddozai2025} tackled Urdu multimodal hate speech with the MMHS11K dataset and a three branch network. One BiLSTM reads the tweet text. Another BiLSTM reads the text taken from the image. An EfficientNetB1 \cite{tan2019} reads the image. The three vectors are concatenated and classified. Their best Urdu result is 81.5\% accuracy at batch size 32, picked from five batch sizes between 22 and 128. Their best English result, on the translated text columns that ship with the dataset, is 75.3\%.

Two things about that design bother us. The first is the fusion step. Concatenation fixes the role of every source in advance, even though the useful source changes from tweet to tweet. And it has no answer for a missing source. In MMHS11K the image text is absent for 72.7\% of training tweets. So for most of the data, one branch gets an empty input, and its output is still concatenated at full size. The second weakness is the encoders. All three are trained from scratch on 8,800 tweets. That is very little data to learn Urdu from. The authors say so themselves, and they point to Transformer encoders such as BERT and ViT as future work \cite{saddozai2025}.

This paper looks at both points, and one more, in a single controlled design. Alongside the fusion rule and the encoder set, we vary where fusion happens: early, where features are combined before classification; intermediate, where representations are exchanged inside the encoders; and late, where separately supervised branch scores are combined at the decision level. Our contributions are:
\begin{itemize}
    \item a fusion block that pairs masked cross-modal attention with per feature gating, including a forced zero gate for a missing modality;
    \item a version of the baseline's own future work direction, with a shared XLM-RoBERTa encoder \cite{conneau2020} for the two text sources and a Vision Transformer \cite{dosovitskiy2021} for the image;
    \item a controlled comparison of early, intermediate, and late fusion on identical encoders, data split, and training seed, together with three seed studies on the original encoders and on the early, intermediate, and late fusion configurations, and McNemar tests throughout, so each design factor can be judged on its own;
    \item a bilingual evaluation that mirrors the baseline paper, training the best system separately on the Urdu columns and on the English translation columns of MMHS11K, with a per class error analysis of every main configuration.
\end{itemize}

The rest of the paper runs as follows. Section II reviews related work on multimodal hate speech, fusion strategies, pre-trained encoders, and Urdu hate speech detection. Section III presents the proposed method and its three fusion placements. Section IV describes the dataset in detail. Section V gives the experimental setup, Section VI the results and error analysis, and Sections VII to IX the discussion, limitations, and conclusion.

\section{Related Work}
\subsection{Multimodal hate speech detection}
The Hateful Memes challenge \cite{kiela2020} showed that meme classification needs real interaction between text and image. Simple fusion of strong unimodal models was hard to beat by a wide margin. The winning systems improved over unimodal baselines by combining modalities, but no fusion scheme won by a large margin. MMHS150K \cite{gomez2020} showed similar behaviour for tweets in English: multimodal models helped most on the subset of tweets whose text alone was ambiguous. For Urdu, Saddozai et al.\ \cite{saddozai2025} give us both the dataset we use and the baseline architecture. A recent survey of Urdu hate speech detection \cite{hussain2025} confirms how young this subfield is. Most published work is text only, most of it is recent, and multimodal Urdu resources begin with MMHS11K.

Our team read 19 papers published between 2024 and 2026 on multimodal and multilingual hate speech. Three observations from that reading shaped this study. First, attention based fusion is still a minority choice, but it is growing. Multi-level attention architectures and shared task systems on meme data report that attention over modality tokens beats plain concatenation of pooled features. The clearest gains show up on small training sets, where the concatenated input is large relative to the data. Second, large vision-language models are now applied to meme classification both by fine-tuning and by prompting, reaching strong zero shot results on English benchmarks. These systems read the image text internally and have no separate OCR branch. That matters for our dataset, because the baseline paper's own ablations show an image text only branch performing near chance for Urdu. Third, low resource South Asian work on Bengali and Nepali memes reports the same pattern we find for Urdu: pre-trained multilingual encoders transfer well, script specific effects are real, and annotated data, not model capacity, is the binding constraint.

\subsection{Fusion strategies and fusion placement}
Fusion methods are usually grouped by where the modalities meet. In early fusion, feature vectors are combined before classification. Concatenation is the simplest choice and still the most common one, and it is the baseline paper's design. Attention based early fusion replaces the fixed combination with data dependent weights, so each sample decides how much each source contributes. In intermediate fusion, the modalities interact while their representations are still being formed. The Multimodal Bottleneck Transformer \cite{nagrani2021} is a well known example. It fuses audio and visual streams at several layers of a Transformer through a small set of bottleneck tokens, and reports gains over late fusion on large audio-visual benchmarks. Joint embedding approaches such as CLIP \cite{radford2021} take a different route. They align the modalities in a shared space during pre-training, after which fusion at the task level can be light. In late fusion, each branch produces its own score and the scores are combined, by averaging, by a voting rule, or by learned weights.

What the literature rarely does is compare placements head to head on one task with everything else fixed. Placement results from large video benchmarks, where training sets hold hundreds of thousands of clips, need not transfer to a dataset of 8,800 tweets. That gap is what our placement study addresses.

\subsection{Pre-trained encoders and transfer learning}
The scaled dot-product attention of Vaswani et al.\ \cite{vaswani2017} is the standard way to let a set of tokens exchange information, and gated units have a long history of controlling how much of a signal is passed on. Built on this machinery, BERT \cite{devlin2019} and its multilingual extension XLM-R \cite{conneau2020} supply text representations trained on far more data than any single task dataset, and ViT \cite{dosovitskiy2021} does the same for images by treating an image as a sequence of patches. For a low resource language this transfer is not a luxury. An encoder trained from scratch on a few thousand Urdu tweets must learn the language and the task at the same time, while a pre-trained encoder only has to learn the task. Evidence from text only Urdu work points the same way. Bhatti et al.\ \cite{bhatti2024}, working on toxic comment detection in cursive languages, found fine-tuned Transformer models ahead of other approaches on Urdu text, with BERT reaching 85.45\% accuracy on their corpus. The baseline paper itself names Transformer encoders as its first future work direction \cite{saddozai2025}.

\subsection{Urdu hate speech and the missing modality problem}
Urdu hate speech research faces limited annotated data, informal spelling, code-switching with English and Roman Urdu, and the Nastaliq script, whose cursive, context dependent letter forms make tokenisation and OCR harder than for Latin scripts \cite{hussain2025,bhatti2024}. Roman Urdu corpora exist and reach high scores with text models, but they sidestep the script problem rather than solving it. Multimodal Urdu data is scarcer still, and MMHS11K is, to our knowledge, the only public Urdu dataset that pairs tweets with their images and labels.

One property of this data has received little attention: the image text modality is usually absent. Social media images often carry no text at all, and in MMHS11K 72.7\% of training tweets have no image text. A fusion rule that concatenates all branches at full size spends a fixed share of its input on an empty branch for most samples. Explicit handling of a missing modality, by masking it out of attention and forcing its gate to zero, is rare in the systems we reviewed. It is one of the two design points this paper isolates.

\section{Proposed Method}
\begin{figure}[t]
    \centering
    \includegraphics[width=\columnwidth]{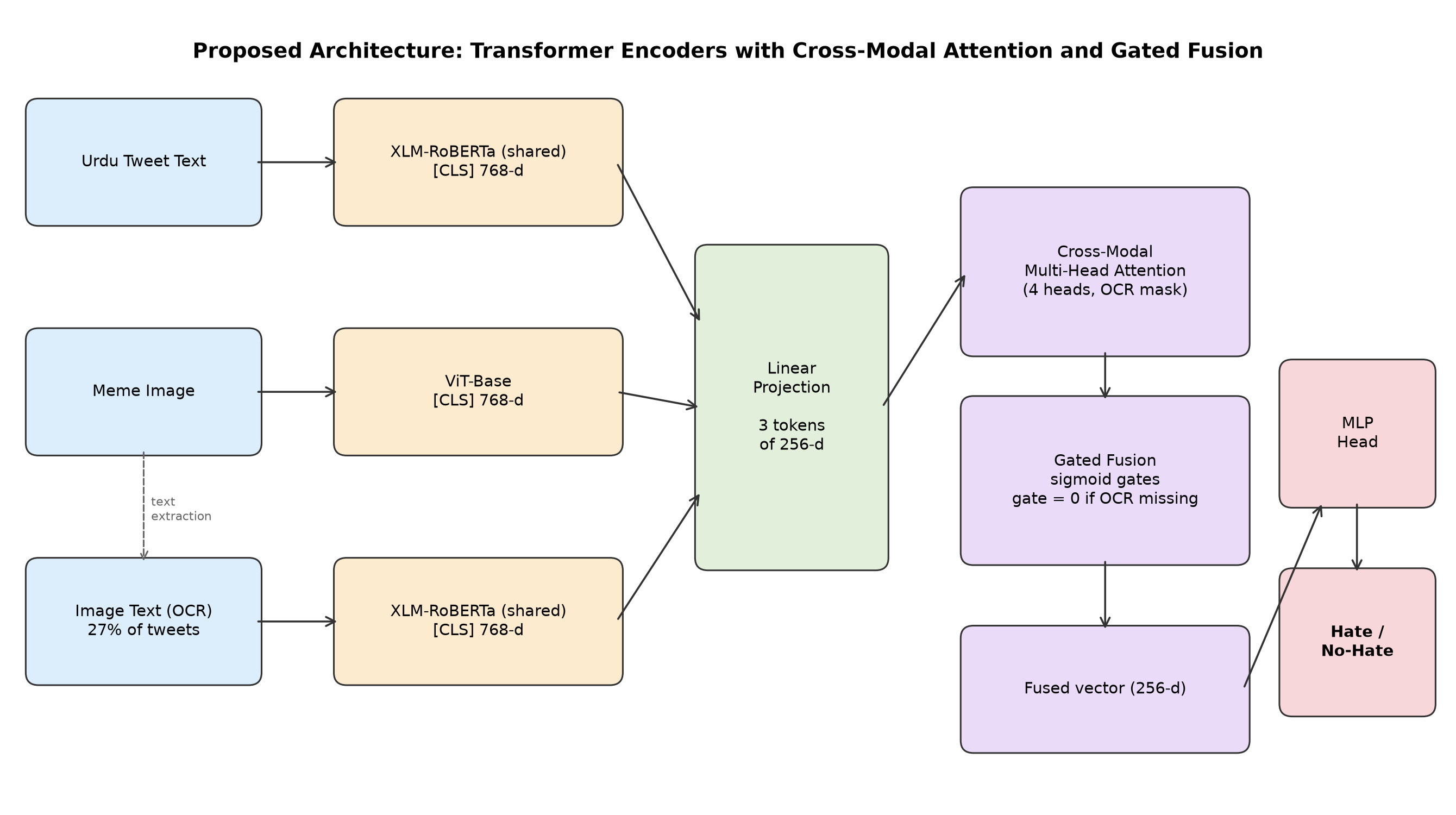}
    \caption{The proposed architecture with Transformer encoders. The OCR text branch is absent in about 73\% of samples and is removed by the attention mask and a forced zero gate.}
    \label{fig:arch}
\end{figure}

\begin{figure*}[t]
    \centering
    \includegraphics[width=0.95\textwidth]{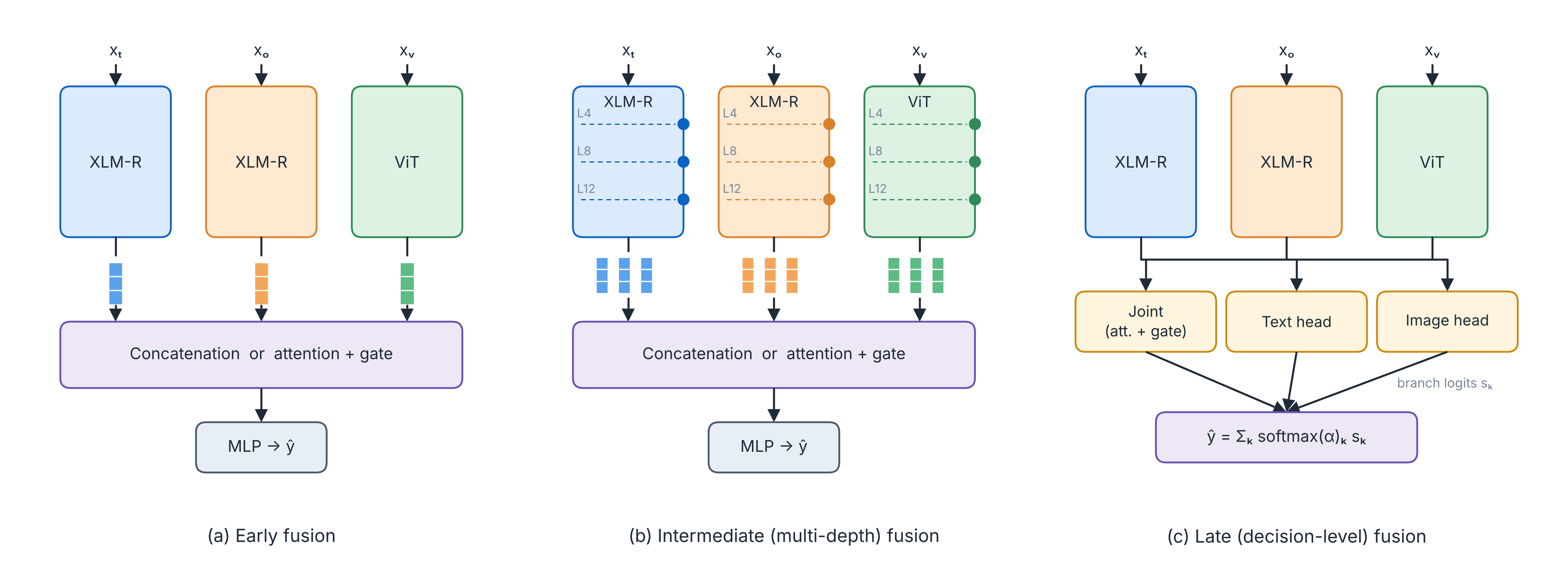}
    \caption{The three fusion placements compared on identical encoders, split, and seed. (a) Early fusion combines the final [CLS] vectors. (b) Intermediate fusion combines the [CLS] states read after layers 4, 8, and 12 of each encoder (nine tokens plus a depth embedding); the encoders do not exchange information. (c) Late fusion combines the logits of a joint branch, a text branch, and an image branch with learned softmax weights.}
    \label{fig:placements}
\end{figure*}

Figure~\ref{fig:arch} shows the main system. Each sample provides a tweet text $x_t$, an image $x_v$, and the image text $x_o$, with a presence indicator $m_o \in \{0,1\}$ for the image text. Figure~\ref{fig:placements} shows the three placements side by side.

\subsection{Encoders}
In the Transformer configuration, one XLM-RoBERTa base encoder is shared by both text sources. We take the classification token output for each sequence,
\begin{equation}
    h_t = \mathrm{XLMR}(x_t)_{[\mathrm{CLS}]}, \qquad h_o = \mathrm{XLMR}(x_o)_{[\mathrm{CLS}]},
\end{equation}
and the ViT classification token for the image, $h_v = \mathrm{ViT}(x_v)_{[\mathrm{CLS}]}$, all in $\mathbb{R}^{768}$. Each vector is projected to a shared space of size $d = 256$ by its own linear map, $z_i = W_i h_i + b_i$, giving three modality tokens $Z = [z_t; z_o; z_v]$. Sharing one text encoder across the tweet and the image text halves the text parameters relative to two separate encoders. It also puts both texts in the same representation space before fusion, which concatenation of separately trained encoders does not guarantee.

In the original configuration, the encoders of the baseline paper are kept: two BiLSTMs for the texts and EfficientNetB1 for the image, trained either with a frozen image backbone or end to end.

\subsection{Early fusion: cross-modal attention with gated fusion}
Multi-head self-attention runs over the three tokens. For one head,
\begin{equation}
    \mathrm{Attn}(Z) = \mathrm{softmax}\!\left(\frac{Q K^{\top}}{\sqrt{d_k}} + M\right) V,
\end{equation}
with $Q, K, V$ linear maps of $Z$, $d_k = 64$, four heads, and a mask $M$ that sets the scores of the image text token to $-\infty$ in both directions when $m_o = 0$. A missing source therefore cannot influence the attended tokens $A = [a_t; a_o; a_v]$.

Fusion then uses a gate per token and per feature,
\begin{equation}
    g_i = \sigma(W_g a_i + b_g) \odot p_i, \qquad
    f = \frac{\sum_i g_i \odot a_i}{\sum_i g_i + \varepsilon},
\end{equation}
where $p = [1, m_o, 1]$ forces the gate of a missing source to zero. The fused vector $f$ is a weighted average of the attended tokens, with weights that depend on the sample and vanish exactly for an absent modality. The baseline fusion we compare against is plain concatenation of the encoder outputs, $f_{\mathrm{cat}} = [h_t; h_o; h_v]$, with everything else in the system unchanged. Because the combination happens on features, before classification, we refer to both variants as early fusion.

\subsection{Intermediate fusion variant}
In the intermediate variant, fusion moves inside the encoders. We take the hidden states of both Transformer encoders at layers 4, 8, and 12, so each source contributes three depth tokens and the model works with nine tokens in total. A learned depth embedding marks which layer each token came from, and the image text tokens are masked at every depth when $m_o = 0$. The nine tokens are then combined either by concatenation or by the attention and gate block of Section III-B. The idea is simple: the modalities can inform each other while representations are still being formed, rather than only at the end. Unlike bottleneck designs \cite{nagrani2021}, the exchange here is unconstrained. Every depth token of every source can attend to every other, which makes the variant a clean test of whether mid level exchange by itself helps at this scale.

\subsection{Late fusion variant}
In the late variant, one trained system produces three logit vectors for each sample: one from the joint attention and gate model, one from a text branch classifier that sees the two text sources, and one from an image branch classifier. The final score is a learned weighted sum,
\begin{equation}
    s = \sum_{k} w_k \, s_k, \qquad w = \mathrm{softmax}(\alpha),
\end{equation}
where $k$ ranges over the joint, text, and image branches and the weights $w$ are learned during training rather than set by hand. Training minimises the cross-entropy of the combined score together with small auxiliary losses on each branch,
\begin{equation}
    \mathcal{L} = \mathcal{L}_{\mathrm{comb}} + 0.1 \left( \mathcal{L}_{\mathrm{joint}} + \mathcal{L}_{\mathrm{text}} + \mathcal{L}_{\mathrm{image}} \right),
\end{equation}
which keeps every branch a competent classifier in its own right and makes the branch level analysis of Section VI possible.

\subsection{Classifier and training}
The fused representation is classified by a two layer perceptron with ReLU and dropout 0.3, trained with cross-entropy. Transformer encoders are fine-tuned with AdamW \cite{loshchilov2019} at learning rate $2 \times 10^{-5}$ while the fusion block and head use $5 \times 10^{-4}$, batch size 16, at most 10 epochs, and early stopping on validation macro F1 with patience 3. The original configuration follows the baseline recipe, Adam \cite{kingma2015} at $10^{-3}$, batch size 32, at most 30 epochs, patience 6. The Transformer systems have about 365 million parameters in total (365.0 million for the concatenation variant and 365.4 million for our fusion), almost all of them in the two pre-trained encoders. The fusion block itself is a small fraction of the model. That is exactly why the encoder and fusion effects can be separated experimentally.

\section{Dataset}
MMHS11K was released by Saddozai et al.\ \cite{saddozai2025} together with the baseline paper and is publicly available under a CC BY 4.0 licence (doi: 10.6084/m9.figshare.27310764.v3). It contains 11,000 tweets with images, collected from Twitter and labelled Hate or No\_Hate in exactly equal proportions. The creators split the data into a training file of 8,800 tweets and a test file of 2,200 tweets; we use both files exactly as released.

\begin{figure}[t]
    \centering
    \includegraphics[width=\columnwidth]{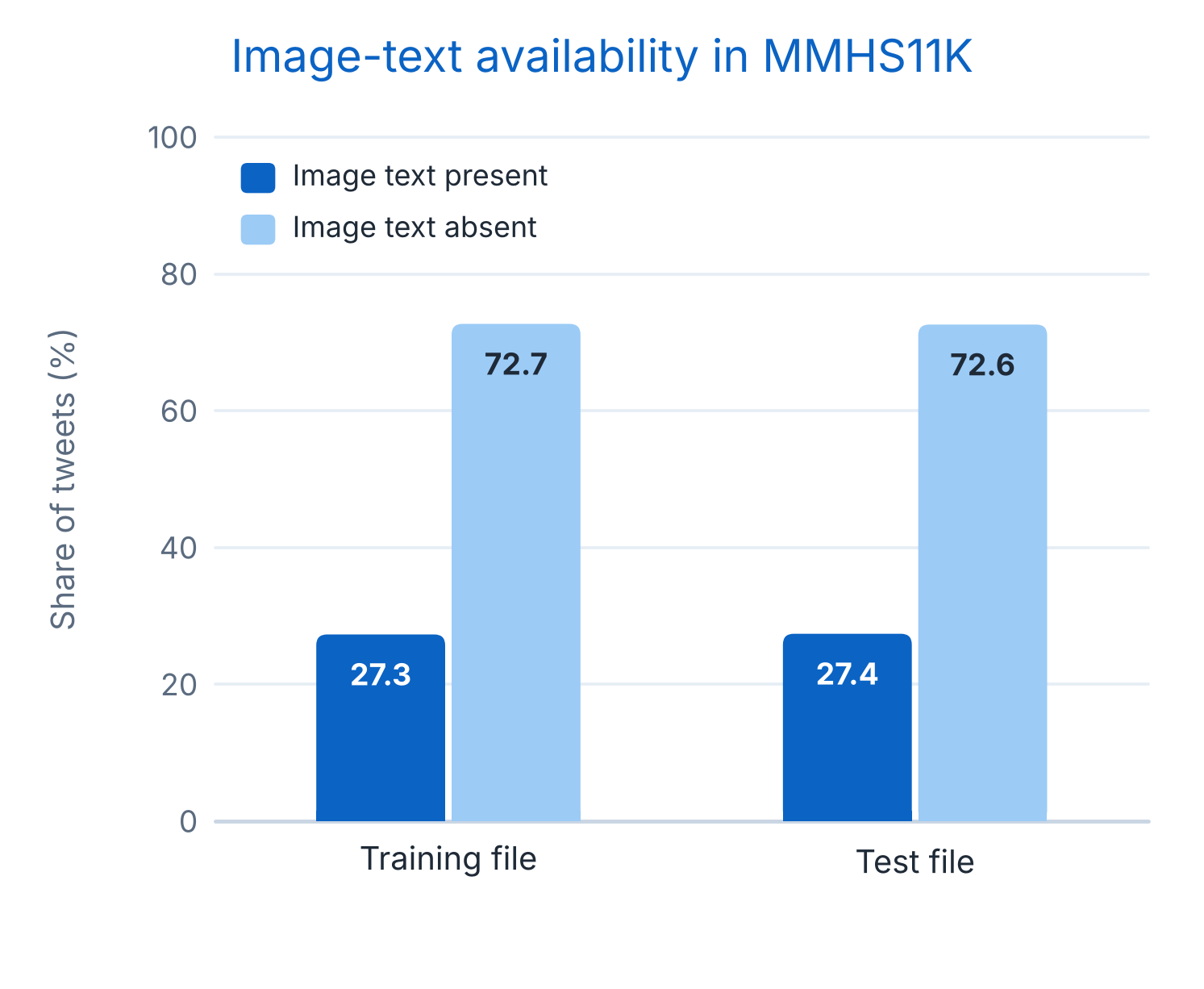}
    \caption{Share of MMHS11K tweets with and without image text in the released training and test files.}
    \label{fig:avail}
\end{figure}

Each record carries five content fields: the Urdu tweet text, the image, the text extracted from the image (OCR text), and English translations of both texts, which the dataset ships in parallel columns. Table~\ref{tab:data} summarises the statistics that matter for modelling. Two of them stand out. First, the tweets are short, about 195 characters on average in Urdu, so the text encoders work on brief, informal input. Second, the image text is present in only 27.3\% of training tweets and 27.4\% of test tweets; where it is present it averages about 90 characters. The dataset's three input sources are therefore highly unequal in availability: the tweet text and the image are always there, and the image text is a sometimes signal. A fusion design for this data must treat the third source as optional, which is the premise of our masking and gating design. Figure~\ref{fig:avail} shows the split. The English image text is missing on exactly the same rows as the Urdu one, so the bilingual evaluation of Section VI-E compares languages on identical samples.

\begin{table}[t]
    \centering
    \caption{MMHS11K statistics, computed from the released files.}
    \begin{tabular}{lcc}
        \toprule
        & Training file & Test file \\
        \midrule
        Tweets & 8,800 & 2,200 \\
        Hate / No\_Hate & 4,400 / 4,400 & 1,100 / 1,100 \\
        Image text present & 27.3\% & 27.4\% \\
        Mean tweet length (Urdu) & 195 chars & 196 chars \\
        Mean tweet length (English) & 211 chars & 212 chars \\
        Mean image text length, when present & 89 chars & 92 chars \\
        \bottomrule
    \end{tabular}
    \label{tab:data}
\end{table}

\section{Experimental Setup}
The released training file of 8,800 tweets is split once, stratified with seed 42, into 7,920 training and 880 validation samples. The released test file of 2,200 tweets is used only for final evaluation. Every configuration in this paper uses this same split and the same test file; the only factors that vary across our experiments are the encoders, the fusion rule, the fusion placement, and, for the bilingual run, the language of the text columns.

For the bilingual evaluation we train the late fusion system a second time on the English columns, on exactly the same rows, split, and seed. All other configurations use the Urdu columns, matching the baseline paper's main experiment.

Table~\ref{tab:hyper} collects the training settings of the two configuration families. We report test accuracy, macro F1, and ROC-AUC. Pairs of models are compared with McNemar's test \cite{mcnemar1947} on the same test samples. The original encoder configuration is run with three training seeds (42, 1, 7) and reported as mean and standard deviation. The Transformer early configuration was repeated with training seeds 1 and 7 and is reported as a three-seed mean (Section VI-B), as are the intermediate configurations (Section VI-C) and the late fusion system (Section VI-D). Training used one Tesla T4 GPU on Kaggle. The two early fusion Transformer models took about 36 minutes at seed 42, plus about 114 minutes for the two confirmation seeds; the intermediate fusion pair about 51 at seed 42 plus about 101 for the two confirmation seeds; the late fusion system about 19 minutes for Urdu and about 33 for English.

\begin{table}[t]
    \centering
    \caption{Training settings of the two configuration families.}
    \begin{tabular}{lll}
        \toprule
        & Original & Transformer \\
        \midrule
        Encoders & BiLSTM $\times$2, EffNetB1 & XLM-R base, ViT base \\
        Fusion & concat / ours & concat / ours / late \\
        Batch size & 32 & 16 \\
        Optimiser & Adam, $10^{-3}$ & AdamW, see Sec.~III-E \\
        Max epochs & 30 & 10 \\
        Early stop patience & 6 & 3 \\
        Training seeds & 42, 1, 7 & 42 \\
        \bottomrule
    \end{tabular}
    \label{tab:hyper}
\end{table}

\begin{table}[t]
    \centering
    \caption{Original encoders (BiLSTM and EfficientNetB1), end to end, batch size 32. Three training seeds, test set of 2,200 tweets.}
    \begin{tabular}{lccc}
        \toprule
        Seed & Concat acc. & Proposed acc. & McNemar p \\
        \midrule
        42 & 79.82\% & 80.23\% & 0.678 \\
        1 & 81.23\% & 79.45\% & 0.037 \\
        7 & 79.91\% & 80.91\% & 0.278 \\
        \midrule
        Mean & 80.32 $\pm$ 0.64\% & 80.20 $\pm$ 0.59\% & \\
        \bottomrule
    \end{tabular}
    \label{tab:seeds}
\end{table}

\begin{table*}[t]
    \centering
    \caption{All Urdu configurations on the same test set of 2,200 tweets. The baseline paper reports a single best configuration (batch size 32) rather than a seed average. All Transformer rows are three-seed means (seeds 42, 1, 7).}
    \begin{tabular}{llccc}
        \toprule
        Encoders and fusion placement & Fusion & Acc. & Macro F1 & AUC \\
        \midrule
        Saddozai et al.\ \cite{saddozai2025} & concat & 81.50\% & 81.20\% & n/r \\
        BiLSTM, frozen image backbone, early & concat & 78.23\% & 78.23\% & n/r \\
        BiLSTM, frozen image backbone, early & ours & 78.64\% & 78.64\% & 0.8625 \\
        BiLSTM, end to end, early (3 seeds) & concat & 80.32\% & 80.31\% & 0.8784 \\
        BiLSTM, end to end, early (3 seeds) & ours & 80.20\% & 80.19\% & 0.8791 \\
        Transformer, early (3 seeds) & concat & 87.99\% & 87.98\% & 0.9468 \\
        Transformer, early (3 seeds) & ours & 87.73\% & 87.72\% & 0.9423 \\
        Transformer, intermediate (3 seeds) & concat & 85.73\% & 85.72\% & 0.9246 \\
        Transformer, intermediate (3 seeds) & ours & 81.86\% & 81.84\% & 0.8894 \\
        Transformer, late (3 seeds) & ours & \textbf{87.95\%} & \textbf{87.94\%} & 0.9459 \\
        \bottomrule
    \end{tabular}
    \label{tab:all}
\end{table*}

\begin{table}[t]
    \centering
    \caption{Late fusion system, branch level results on the test set. Weights are the learned combination weights of Eq.~(4). Branch level numbers are for seed 42, the only seed for which they were logged; the Urdu combined scores for seeds 1 and 7 are 87.82\% and 87.91\%. The English combined row is the three-seed mean (87.45\%, 86.77\%, and 87.68\% for seeds 42, 1, and 7).}
    \begin{tabular}{llcc}
        \toprule
        Language & Branch & Acc. & AUC \\
        \midrule
        Urdu & joint (weight 0.334) & 88.14\% & 0.9421 \\
        Urdu & text (weight 0.329) & 87.64\% & 0.9303 \\
        Urdu & image (weight 0.337) & 70.55\% & 0.7883 \\
        Urdu & combined & \textbf{88.14\%} & 0.9455 \\
        \midrule
        English & joint (weight 0.340) & 87.05\% & 0.9175 \\
        English & text (weight 0.321) & 85.73\% & 0.9178 \\
        English & image (weight 0.339) & 72.91\% & 0.7985 \\
        English & combined & \textbf{87.30\%} & 0.9331 \\
        \bottomrule
    \end{tabular}
    \label{tab:branches}
\end{table}

\begin{table*}[t]
    \centering
    \caption{Per class precision (P), recall (R), and F1 (\%) on the test set, for the Transformer configurations. Values are for the seed-42 run of each configuration.}
    \begin{tabular}{lcccccc}
        \toprule
        & \multicolumn{3}{c}{Hate} & \multicolumn{3}{c}{No\_Hate} \\
        Configuration & P & R & F1 & P & R & F1 \\
        \midrule
        Transformer, early, concat & 86.30 & 89.91 & 88.07 & 89.47 & 85.73 & 87.56 \\
        Transformer, early, ours & 85.80 & 89.00 & 87.37 & 88.57 & 85.27 & 86.89 \\
        Transformer, intermediate, concat & 86.37 & 80.64 & 83.40 & 81.84 & 87.27 & 84.47 \\
        Transformer, intermediate, ours & 89.60 & 80.64 & 84.88 & 82.40 & 90.64 & 86.32 \\
        Transformer, late, ours (Urdu) & 87.56 & 88.91 & 88.23 & 88.73 & 87.36 & 88.04 \\
        Transformer, late, ours (English) & 90.47 & 83.73 & 86.97 & 84.86 & 91.18 & 87.91 \\
        \bottomrule
    \end{tabular}
    \label{tab:perclass}
\end{table*}

\section{Results}
\subsection{Original encoders}
\begin{figure}[t]
    \centering
    \includegraphics[width=\columnwidth]{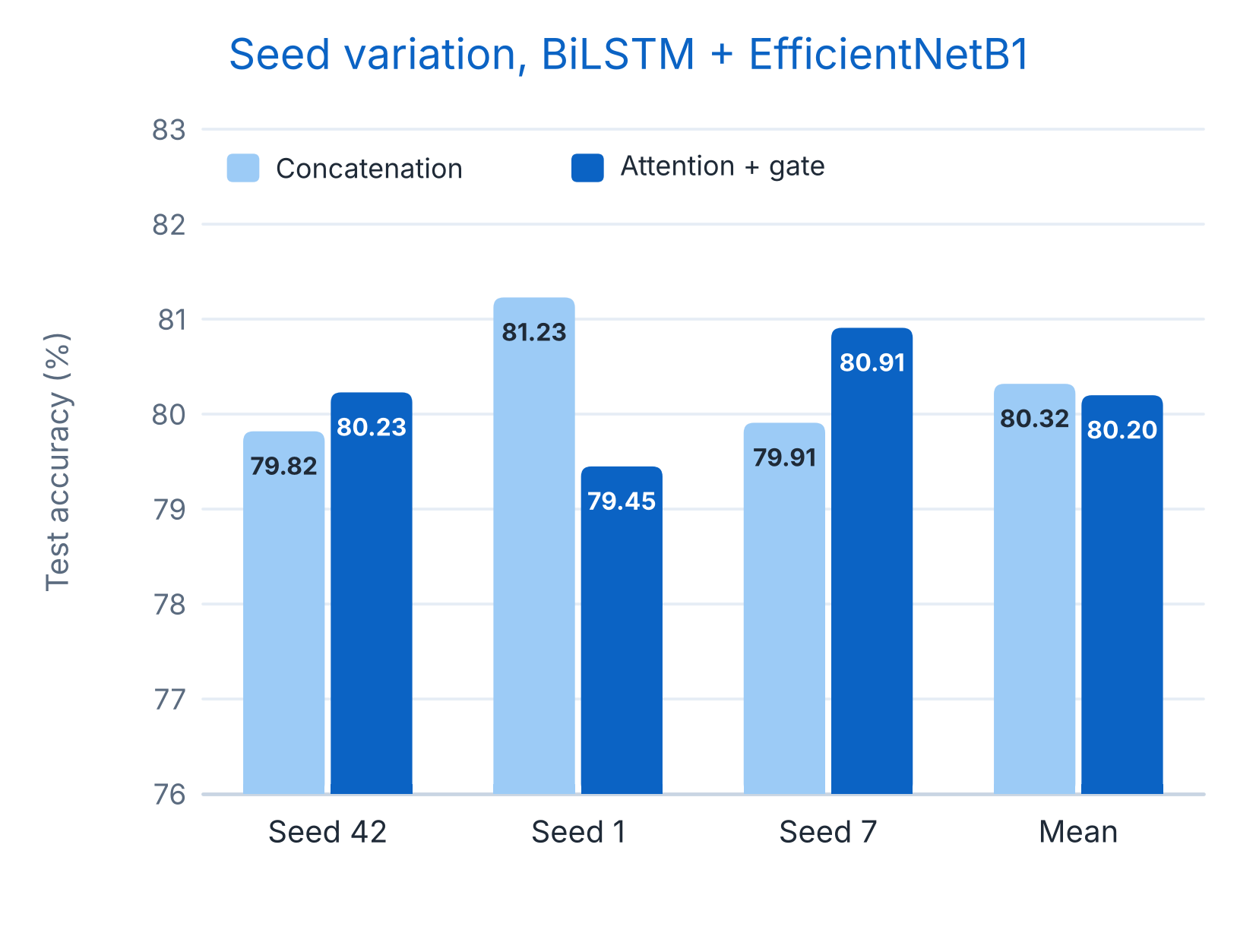}
    \caption{Test accuracy of BiLSTM and EfficientNetB1 trained end to end, per training seed and averaged. McNemar p between the two rules: 0.678 (seed 42), 0.037 (seed 1), 0.278 (seed 7).}
    \label{fig:seedvar}
\end{figure}

Table~\ref{tab:seeds} gives the per seed picture for the original encoders trained end to end. The winner changes with the seed. Our fusion wins seeds 42 and 7 and loses seed 1. The three seed means, 80.32\% for concatenation and 80.20\% for our fusion, are the same for practical purposes. Both sit below the 81.5\% reported by the baseline paper. With a frozen image backbone our fusion is slightly ahead of concatenation (78.64\% against 78.23\%, McNemar p = 0.685). A single earlier session of the same end to end setup scored 81.77\% for concatenation and 80.41\% for our fusion (p = 0.0995), with our fusion ahead on validation F1. Read together with the seed study, the message is clear: the two fusion rules are tied on these encoders, with run to run variation of up to about two points. That is why we do not read anything into differences smaller than the seed spread. Figure~\ref{fig:seedvar} plots the per-seed accuracies.

\subsection{Transformer encoders, early fusion}
\begin{figure}[t]
    \centering
    \includegraphics[width=\columnwidth]{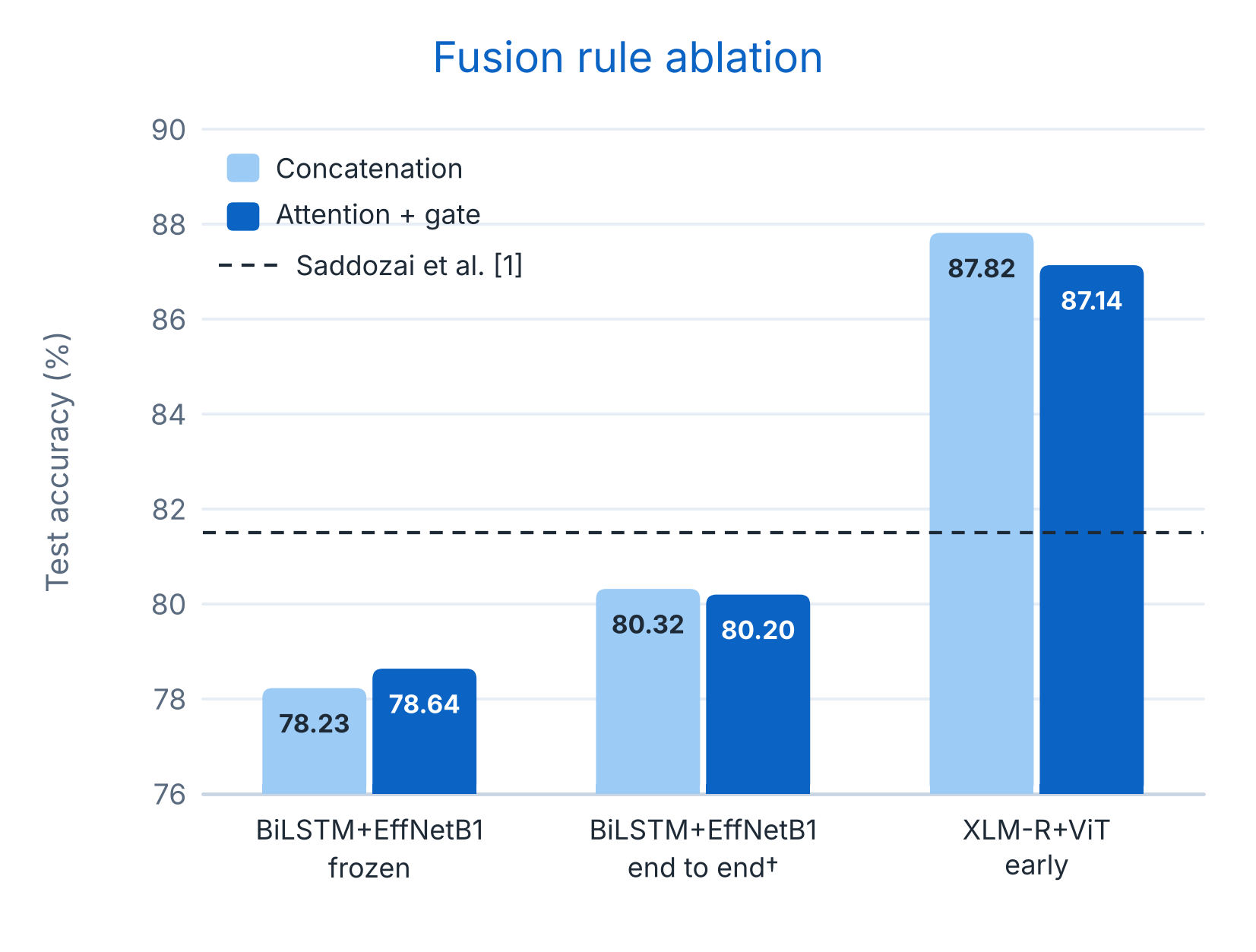}
    \caption{Fusion rule ablation on Urdu. Within each group only the fusion rule changes. The end-to-end bars are three-seed means; the frozen and early bars are seed 42. The dashed line is the 81.5\% reported by Saddozai et al.\ \cite{saddozai2025}.}
    \label{fig:ablation}
\end{figure}

\begin{figure}[t]
    \centering
    \includegraphics[width=\columnwidth]{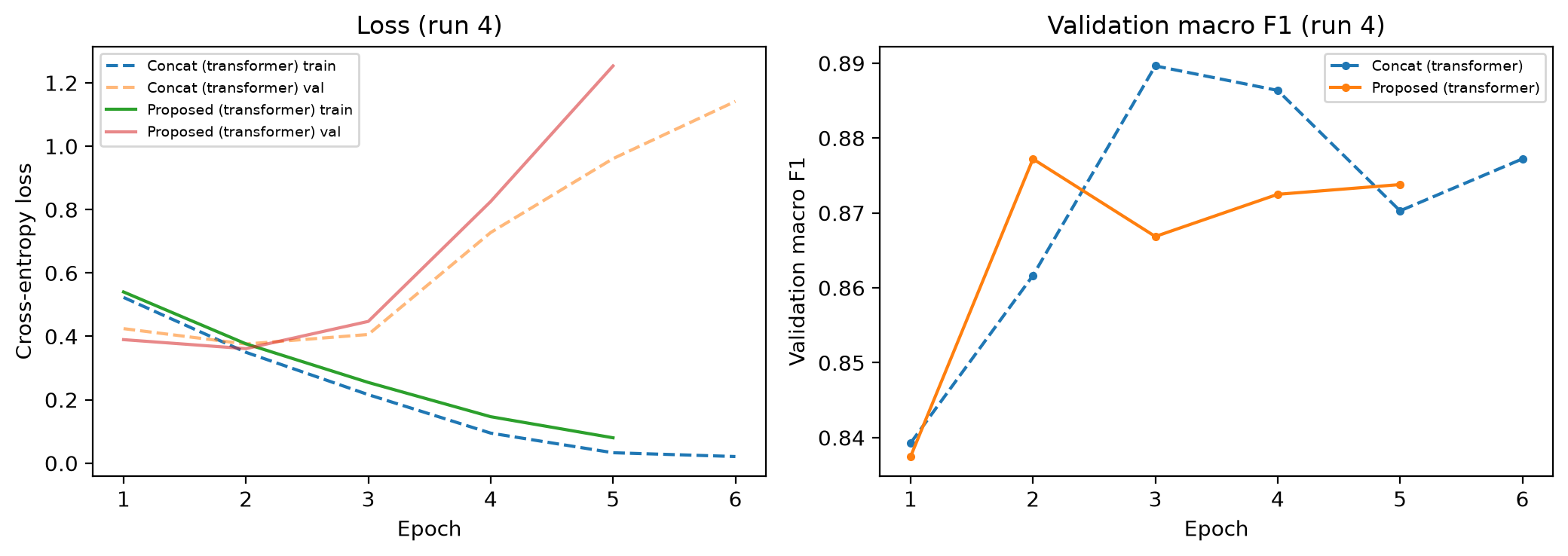}
    \caption{Training loss and validation macro F1 for the two Transformer models with early fusion. Both peak early and are stopped by the validation criterion.}
    \label{fig:curves}
\end{figure}

\begin{figure*}[t]
    \centering
    \includegraphics[width=0.92\textwidth]{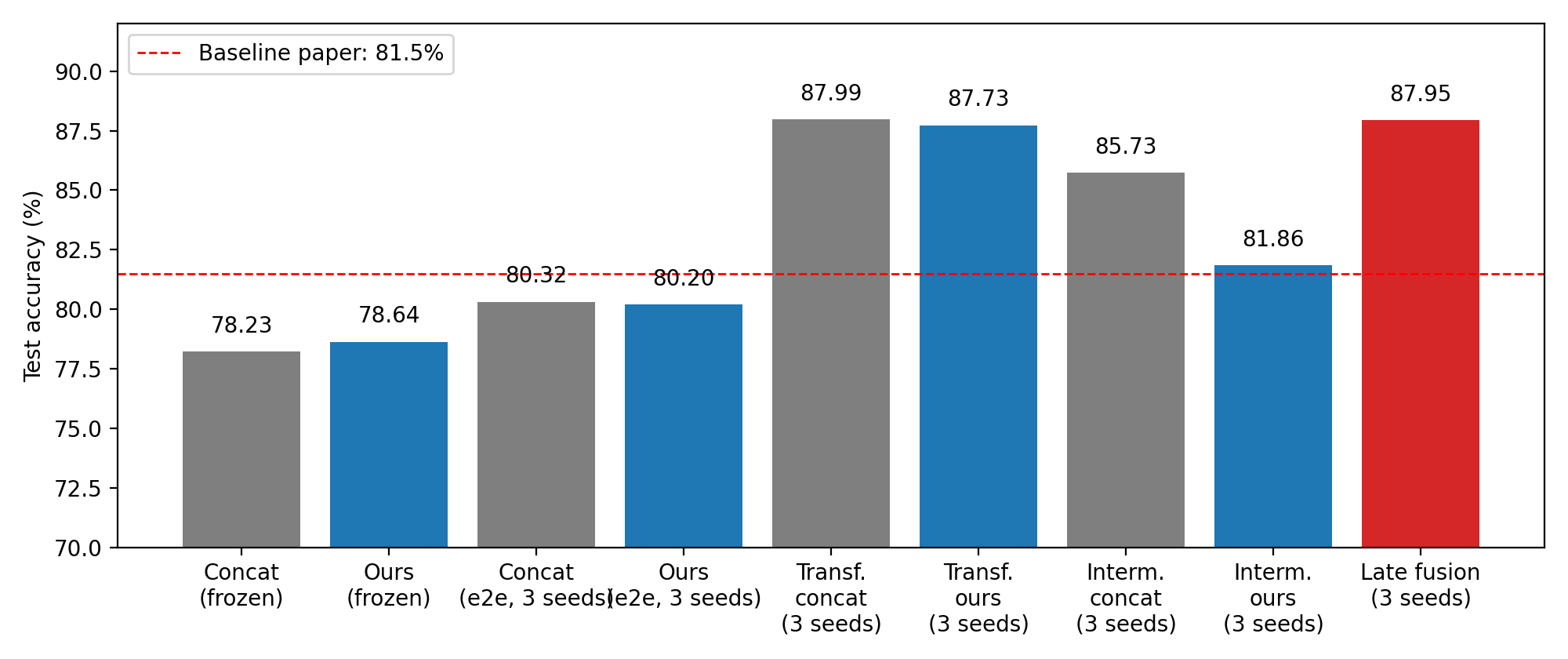}
    \caption{Test accuracy of all Urdu configurations on the 2,200 tweet test set. The dashed line is the baseline paper's reported 81.5\%. Encoder replacement produces the large jump; fusion placement orders the Transformer systems, with late fusion highest and intermediate fusion lowest. All Transformer bars are three-seed means, as are the BiLSTM end-to-end bars; the frozen-encoder bars are single-seed.}
    \label{fig:bars}
\end{figure*}

The picture changes completely with Transformer encoders (Table~\ref{tab:all} and Fig.~\ref{fig:bars}). Over three training seeds concatenation averages 87.99\% $\pm$ 0.15 and our fusion 87.73\% $\pm$ 0.44 (seed 42: 87.82\% and 87.14\%; seed 1: 87.95\% and 87.86\%; seed 7: 88.18\% and 88.18\%). Our fusion averages 6.23 points above the baseline paper's 81.5\%, and about seven and a half points above the same system on the original encoders. The difference between the two fusion rules on Transformer encoders is again small and not significant (McNemar p = 0.293 at seed 42). Figure~\ref{fig:ablation} isolates the fusion rule: within each encoder group only the fusion rule changes. Figure~\ref{fig:curves} shows the validation behaviour of both models: each reaches its best validation score within the first three epochs, and the early stopping criterion selects that checkpoint.

\begin{figure*}[t]
    \centering
    \includegraphics[width=0.95\textwidth]{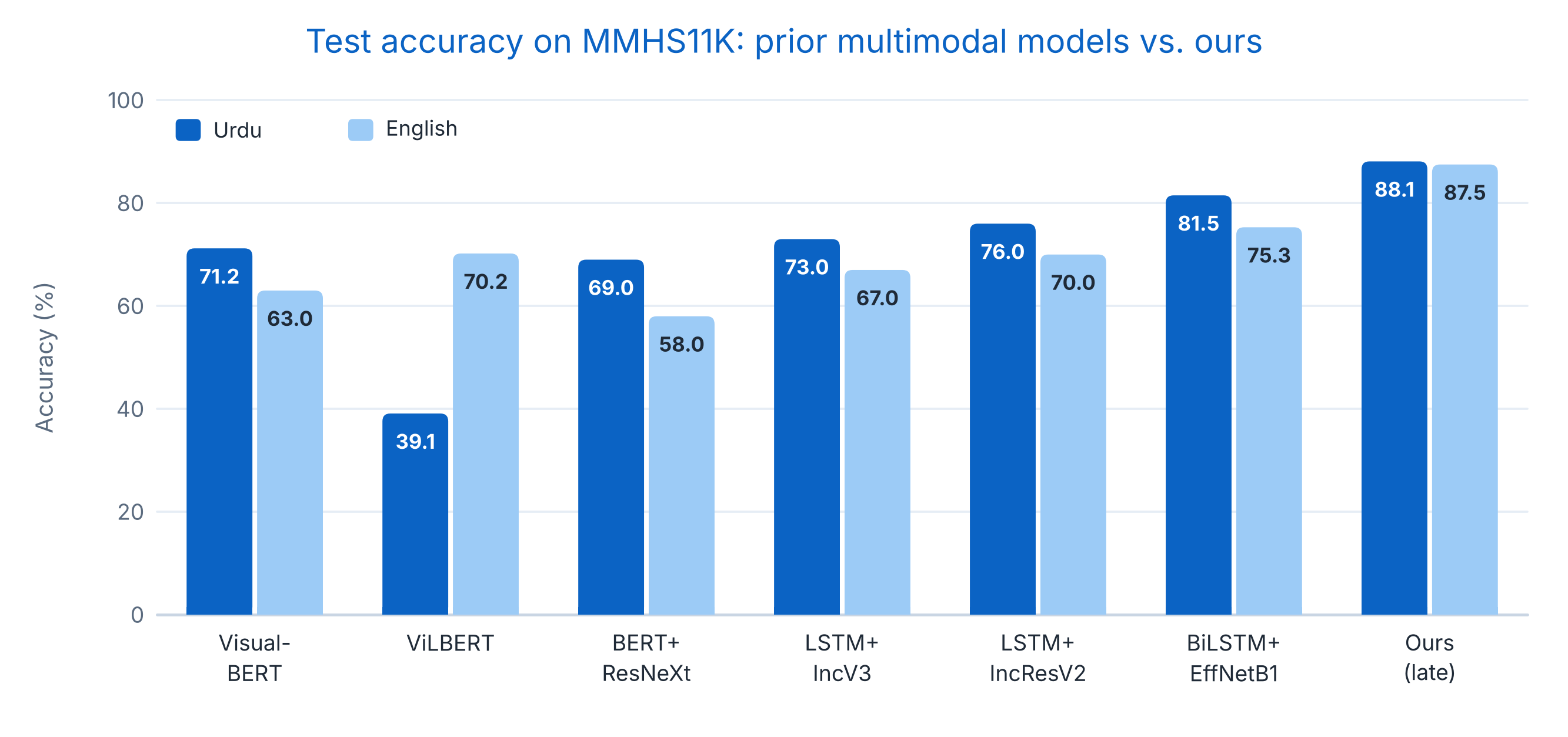}
    \caption{Test accuracy on MMHS11K for the prior multimodal models reported by Saddozai et al.\ \cite{saddozai2025} and for our late-fusion system (seed 42), on the Urdu and the English text columns.}
    \label{fig:prior}
\end{figure*}

Figure~\ref{fig:prior} sets our late-fusion system, at seed 42, against the earlier multimodal models the baseline paper reports.

\subsection{Intermediate fusion}
\begin{figure}[t]
    \centering
    \includegraphics[width=\columnwidth]{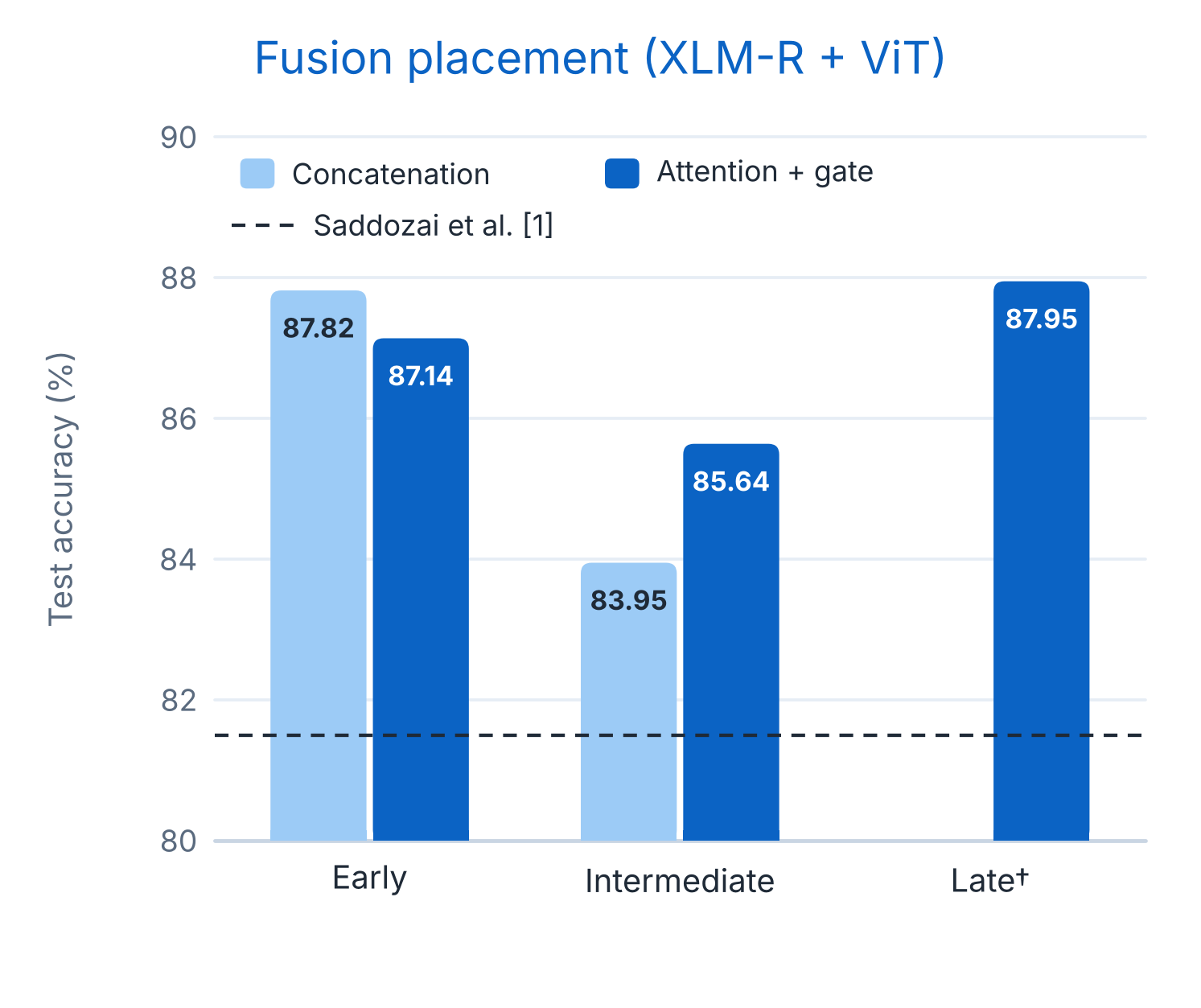}
    \caption{Test accuracy by fusion placement with XLM-R and ViT encoders. Early and intermediate bars are seed-42 runs; the late bar is the three-seed mean. Late fusion is run with our fusion rule only.}
    \label{fig:placement}
\end{figure}

Moving fusion inside the encoders hurt both fusion rules. Over three training seeds, concatenation averaged 85.73\% $\pm$ 1.26 (down from 87.99\% $\pm$ 0.15 at the early placement) and our fusion averaged 81.86\% $\pm$ 3.84 (down from 87.73\% $\pm$ 0.44). The three-seed picture flips the single-seed reading. At seed 42 our fusion was significantly better (McNemar p = 0.0136). But at seed 7 it fell to 76.59\% while concatenation held at 86.64\%, so concatenation averages 3.87 points ahead. Our fusion clears the baseline paper's 81.5\% by only 0.36 points on average, against 4.23 for concatenation. Seed 7 shows the instability directly: its validation loss rose from 1.06 to 2.41 over five epochs before early stopping at epoch 6. Intermediate fusion is a negative result in this setup, and an unstable one for our fusion rule. Exchanging representations at several depths made both models worse, not better. The per class analysis in Section VI-F (seed 42) shows the damage is concentrated in one place, the recall of the Hate class. Figure~\ref{fig:placement} compares the three placements: the early and intermediate bars are the seed-42 runs and the late bar is the three-seed mean.

\subsection{Late fusion}
\begin{figure}[t]
    \centering
    \includegraphics[width=\columnwidth]{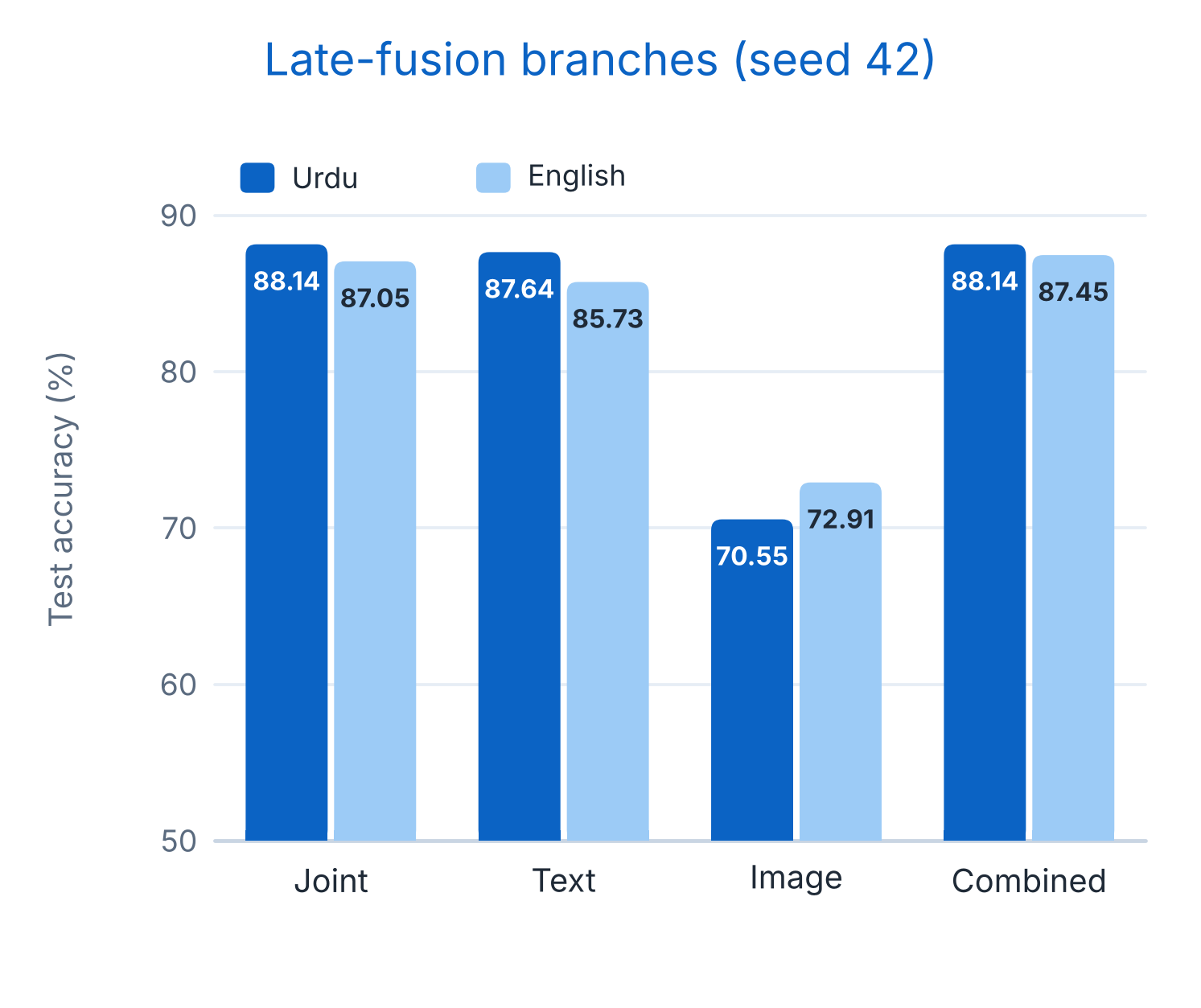}
    \caption{Test accuracy of each late-fusion branch alone and of the learned combination (seed 42), for the Urdu and the English text columns.}
    \label{fig:branches}
\end{figure}

The late fusion system is the strongest configuration we trained, at 87.95\% accuracy and 87.94\% macro F1 on Urdu averaged over three training seeds (seed 42: 88.14\%, seed 1: 87.82\%, seed 7: 87.91\%; AUC 0.9459). That is 0.22 points above our early fusion Transformer system and 6.45 points above the baseline paper on average. The worst seed is still 6.32 points above the paper, and the spread across seeds is only 0.32 points, so the headline result is not a lucky seed. Table~\ref{tab:branches} shows where the seed-42 score comes from, and the detail is worth a careful look. The learned combination weights are nearly uniform at every seed (joint 0.334, text 0.329, image 0.337 at seed 42, and close to uniform at seeds 1 and 7 as well). At seed 42 the combined score ties the joint branch exactly on accuracy (both 1,939 of 2,200 correct, with different individual errors), adding only a small AUC gain (0.9455 against 0.9421). So the improvement over the early fusion system comes mainly from the joint branch itself, which is trained here with auxiliary branch losses, and not from the act of combination. Per-branch numbers were logged only for seed 42, so whether the combination itself helps at the other seeds is not established from these runs. We report the system as our best result, with that qualification attached. Figure~\ref{fig:branches} plots the seed-42 branch accuracies for Urdu and English.

\subsection{English evaluation}
Trained on the English translation columns, the same late fusion system reaches 87.30\% $\pm$ 0.39 accuracy averaged over three training seeds (macro F1 87.29\%, AUC 0.9331; per-seed accuracies 87.45\%, 86.77\%, and 87.68\% for seeds 42, 1, and 7). This is 12.00 points above the baseline paper's English result of 75.3\%, and only 0.65 points below the same system on the original Urdu text. The approach transfers across the two languages of the dataset with little loss, or so it seems. The branch pattern repeats (Table~\ref{tab:branches}): the text branch is strong, the image branch is weak, and the learned weights are again close to uniform. In English, unlike Urdu, the combination adds a small gain over the joint branch at seed 42 (87.45\% against 87.05\%).

\subsection{Per class behaviour and error analysis}
Table~\ref{tab:perclass} breaks the Transformer results down by class, and three patterns stand out.

\begin{figure}[t]
    \centering
    \includegraphics[width=\columnwidth]{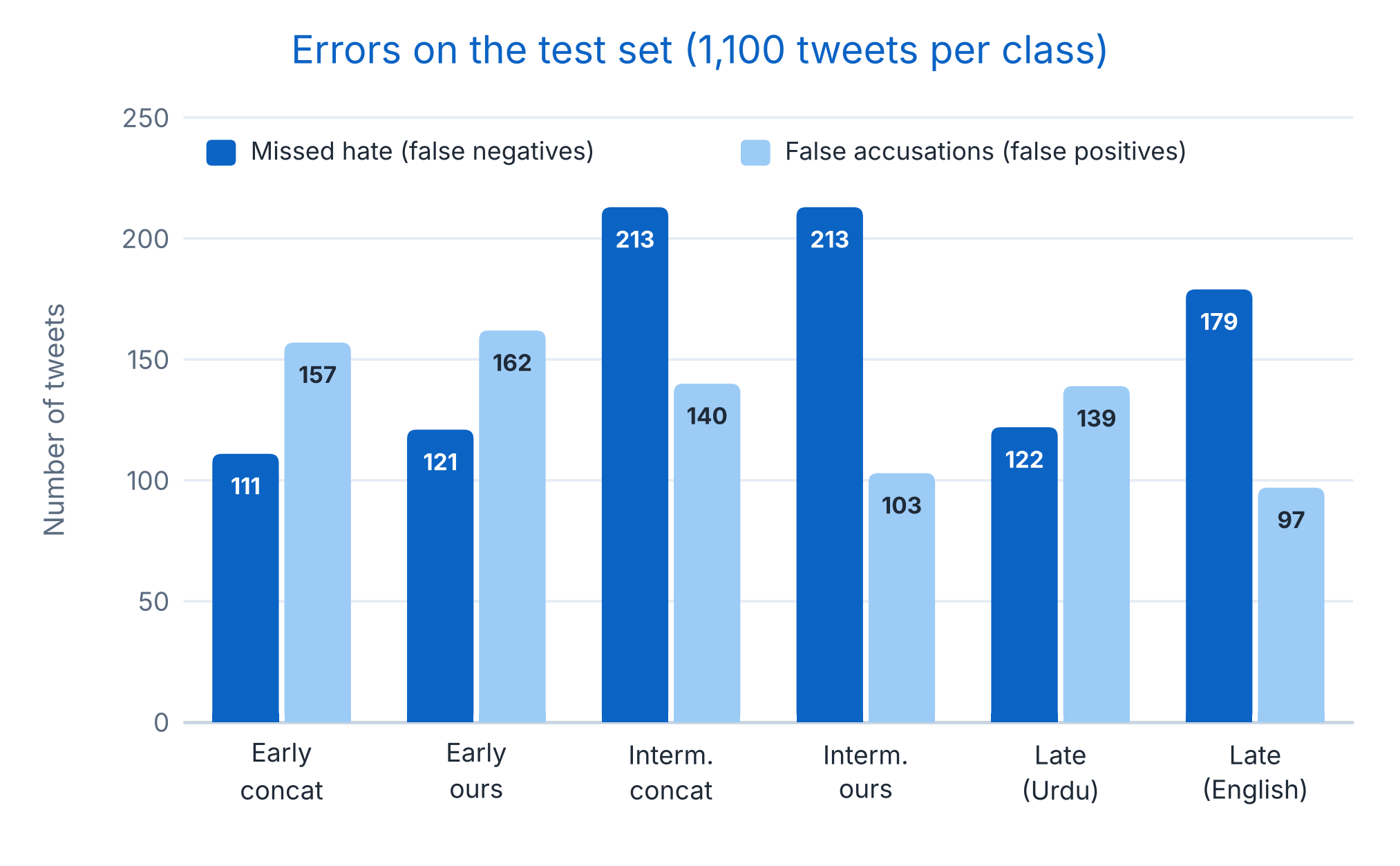}
    \caption{Number of errors per class on the test set (seed 42), from the per-class recalls of Table~\ref{tab:perclass}. There are 1,100 test tweets per class.}
    \label{fig:errors}
\end{figure}

First, the cost of intermediate fusion is specific, not general. At seed 42, both intermediate models miss exactly 213 of the 1,100 Hate tweets, a Hate recall of 80.64\%, while every early and late system misses between 110 and 162. At that seed the intermediate version of our fusion has the highest Hate precision of any configuration (89.60\%) and the best No\_Hate recall (90.64\%). Read together, the intermediate models did not become worse overall so much as more conservative: they accuse less often, and the price is paid in missed hate speech. For a moderation system that asymmetry matters, because the two error types are not equally costly in practice. Figure~\ref{fig:errors} turns the per-class recalls into error counts.

Second, the best Urdu system is balanced. The late fusion model makes 139 false accusations and 122 missed hate cases, with Hate precision 87.56\% and recall 88.91\%. No class is being sacrificed for the other, which is what a balanced dataset should produce when a model is working well.

Third, translation shifts the balance rather than degrading it uniformly. The English system makes fewer false accusations than the Urdu one (97 against 139) but misses more hate (179 against 122; Hate recall 83.73\% against 88.91\%). This fits with translation softening the cues that mark a tweet as hateful: slurs and idioms lose force, the model becomes less willing to accuse, and genuinely hateful tweets slip through. It is also why the English accuracy, although 12.00 points above the baseline paper's English result, should not be read as evidence that the translated task is easier; the error profile is different, not simply better.

Across all configurations, the image branch is the weakest single source (70.55\% accuracy alone in Urdu, 72.91\% in English), and the text branch is the strongest (87.64\% and 85.73\%). The joint model adds a modest margin over the text branch in both languages, which is the expected signature of this dataset: most of the signal is in the tweet text, the image confirms or disambiguates a minority of cases, and the image text, when it exists at all, helps mainly through the joint branch.

\section{Discussion}
The results point to a clear ordering: the three design factors we varied are not equal in effect. The encoders account for the large improvement over the baseline paper. 8,800 tweets cannot teach a network Urdu, while XLM-RoBERTa arrives with that knowledge already in place. Fusion placement comes second. Combining at the decision level gave the best score, combining on final features was close behind, and combining inside the encoders clearly hurt. The early fusion rule itself comes third. The attention and gate block handles the missing image text in a principled way, and it matches concatenation within noise on the original encoders, but it falls short on the Transformer encoders, by 0.26 points on average at the early placement and by 3.87 points on average at the intermediate placement, where its spread across seeds is 3.84 points. The single-seed advantage (p = 0.0136 at seed 42) did not survive repetition, so it does not produce a reliable accuracy gain at this dataset size.

Why did intermediate fusion fail here when bottleneck fusion succeeds on audio-visual benchmarks \cite{nagrani2021}? We see two plausible reasons, and offer them as interpretations rather than findings. The first is scale: those benchmarks train on hundreds of thousands of clips, enough data to re-align two pre-trained encoders around a new exchange mechanism; 7,920 training tweets may simply not be enough to relearn what the exchange disturbs. The second is the nature of the exchange: our variant lets every depth token of every source attend to every other, so the internal features of both encoders are pulled toward the other modality at three depths at once. The conservative error profile of the intermediate models, high precision and low recall on the Hate class, is consistent with representations that have become less decisive. A constrained, bottleneck style exchange \cite{nagrani2021} is the obvious follow up, and our result predicts it would recover part, but likely not all, of the gap to early fusion.

The practical lessons are simple. For low resource multimodal classification, the first unit of effort should go to pre-trained encoders; they are worth roughly seven points here, an order of magnitude more than any fusion choice. The second is to handle missing modalities explicitly, because real social media data is riddled with them and a fusion rule that assumes all inputs are present wastes capacity on empty branches. The third is that decision level combination is a cheap addition: it needs no encoder changes, gives branch level diagnostics for free, and never hurt in our experiments, even where its measured contribution was small.

One more point is worth stating plainly. Urdu multimodal hate speech results in the literature, including the baseline paper's, are single numbers from single runs, often the best of several settings. Our repeated runs show standard deviations from 0.13 points (late fusion) to 3.84 points (our intermediate fusion) across seeds, and up to two points across repeated sessions of one configuration, so gaps of one point or less should not be claimed as improvements without repeated runs. We have applied that rule to our own fusion method first.

\section{Limitations}
The Transformer early configuration is confirmed over three training seeds: concatenation averages 87.99\% $\pm$ 0.15 and our fusion 87.73\% $\pm$ 0.44, so the 0.26 point gap between the two fusion rules at this placement is within noise. The intermediate configurations are likewise confirmed over three seeds, and the result is a caution: our fusion averages 81.86\% $\pm$ 3.84 there, below concatenation (85.73\% $\pm$ 1.26). The late fusion system is confirmed over three training seeds (87.95\% $\pm$ 0.13), as is the English late fusion result (87.30\% $\pm$ 0.39), so no Transformer configuration is reported from a single seed. The late fusion system's headline score ties its own joint branch on accuracy at seed 42, the only seed for which branch numbers were logged, so the contribution of decision level combination specifically remains unproven. The bilingual evaluation covers the late fusion system only, and uses the dataset's own translations, which inherit any translation errors. The image text is taken as provided by the dataset and inherits any OCR errors in it. We did not test constrained intermediate fusion in the bottleneck style, large vision-language models, or training on augmented or combined datasets, all of which could change the placement ranking. Finally, our split keeps 880 training tweets for validation, so our models train on slightly fewer samples than a train on full data model would, which makes the comparison with the baseline paper conservative rather than favourable to us.

\section{Conclusion}
We rebuilt the MMHS11K baseline of Saddozai et al., replaced its concatenation fusion with cross-modal attention and gated fusion that switches off a missing modality, replaced its encoders with the Transformer models its authors proposed as future work, and compared early, intermediate, and late fusion under identical conditions. The fusion rule alone does not beat concatenation: it matches it on the original encoders and falls short on the Transformer encoders, most clearly at the intermediate placement. The encoder change lifts the system to 87.73\% $\pm$ 0.44 averaged over three training seeds. Intermediate fusion is a negative result (81.86\% $\pm$ 3.84 over three seeds, against 85.73\% $\pm$ 1.26 for concatenation), and its cost falls on the recall of the Hate class. Late fusion gives the best Urdu score, 87.95\% averaged over three training seeds (88.14\% for the first seed), with the qualification that its combined score ties its joint branch at seed 42, the only seed for which branch numbers were logged. The same system reaches 87.30\% $\pm$ 0.39 averaged over three training seeds on the English columns, against the baseline paper's 75.3\%, with a distinct, more conservative error profile. The practical lesson for low resource multimodal hate speech is to spend the effort on pre-trained encoders first, to prefer fusion at the feature or decision level over fusion inside the encoders, to design for missing modalities from the start, and to judge fusion ideas only over repeated runs.

\section*{Code Availability}
The experiment code is available at \url{https://github.com/NanaSam0743/urdu-multimodal-hate-speech-fusion}.

\section*{AI Use Disclosure}
Generative AI tools were used under author supervision for coding assistance, drafting, and language editing. The authors checked the experiments, numbers, references, and final text and take full responsibility for the paper.

\end{document}